\documentclass[letterpaper]{article} %
\usepackage[preprint]{aaai2027}  %
\usepackage[hyphens]{url}  %
\usepackage{graphicx} %
\usepackage{natbib}  %
\usepackage{caption} %
\usepackage{amsmath,amssymb}
\usepackage{booktabs}

\newcommand{\method}{CHCL}
\newcommand{\methodfull}{Cross-Modal Heterogeneous Continual Learning}

\title{\method{}: A Cross-Modal Framework for Continual Learning Across~Heterogeneous~Tasks}

\author{
    Mengting Hu\textsuperscript{\rm 1},
    Xuan Li\textsuperscript{\rm 1},
    Zhixin Han\textsuperscript{\rm 2}, Peiyu Xu\textsuperscript{\rm 1},
    Zhiyuan Guang\textsuperscript{\rm 1}, Xiaoru Zhang\textsuperscript{\rm 1},\\
    Wenjie Xue\textsuperscript{\rm 1}, Sicheng Wei\textsuperscript{\rm 1},
    Bingyang Fan\textsuperscript{\rm 1}, Junpeng Huang\textsuperscript{\rm 1},
    Yuhua Zhao\textsuperscript{\rm 2}, Hang Gao\textsuperscript{\rm 3}\corresponding
}

\affiliations{
    \textsuperscript{\rm 1}College of Software, Nankai University, Tianjin, China\\
    \textsuperscript{\rm 2}College of Elite Engineers, Nankai University, Tianjin, China\\
    \textsuperscript{\rm 3}College of Artificial Intelligence, Tianjin University of Science and Technology, Tianjin, China\\
    mthu@mail.nankai.edu.cn
}

\copyrighttext{Author preprint with a technical appendix. Accepted at AAAI-27. Copyright \copyright\ 2027, Association for the Advancement of Artificial Intelligence (www.aaai.org). All rights reserved.}
\begin{document}

\maketitle

\begin{abstract}
Continual learning has emerged as a critical research direction, enabling models to adapt to new tasks without forgetting previously acquired knowledge. While notable progress has been made, existing studies typically assume both a homogeneous modality configuration and a uniform prediction interface. This overlooks a practical scenario where models must sequentially learn tasks that transition from text-only to multimodal inputs and expose different outputs, from sentence-level classification to token-level structured prediction. We study this heterogeneous task-incremental setting and propose \textbf{\method{}} (\methodfull{}), a mixture-of-experts framework for continual learning under changing modalities and prediction interfaces. It comprises two key components: (1) \textit{Task-Aware Mixture-of-Experts}, a fixed-capacity LoRA expert pool with task-aware routing and Top-$K$ expert freezing, which preserves and reuses knowledge across heterogeneous task heads; and (2) \textit{Residual-Bridged Mixture-of-Experts}, a dedicated MoE module that transforms fused image-text features and injects them through an adaptively gated residual bridge, maintaining a stable text-centered representation when modalities change. We construct two eight-task sequences from Twitter2015/2017, covering sentiment classification, aspect extraction, named entity recognition, and aspect-based sentiment analysis in text-only and multimodal forms. Across three dataset settings, \method{} substantially outperforms regularization, replay, and MoE-adapter baselines while keeping both pretrained backbones frozen.
\end{abstract}

\section{Introduction}
Continual learning (CL)~\cite{ring1994continual}, also known as lifelong learning~\cite{thrun1995lifelong}, aims to enable machine learning models to acquire new knowledge while preserving previously learned capabilities~\cite{mccloskey1989catastrophic,french1999catastrophic}. This paradigm is crucial for AI systems deployed in dynamic environments. Unlike traditional learning paradigms that assume static datasets, continual learning addresses \textit{catastrophic forgetting}, where neural networks dramatically lose previously acquired knowledge when trained on new tasks~\cite{kirkpatrick2017overcoming}. Significant progress has been made in image classification~\cite{rebuffi2017icarl,mallya2018packnet}, natural language understanding~\cite{ke2023continual}, and vision-language adaptation~\cite{yu2024boosting,zheng2023preventing}.

Despite this progress, existing studies remain limited in two related aspects: \textbf{modality homogeneity} and \textbf{task-interface homogeneity}. Most methods focus either on purely unimodal tasks or assume that every task is multimodal~\cite{yu2024boosting,chen2025clmoe}. Recent multimodal LLM continual learning studies address sequential instruction following through a unified text-generation interface~\cite{zhang2025mergerealign,li2025mllmcl}. By contrast, discriminative language systems may expose sentence-level classification and token-level structured-prediction heads with different label spaces. These are heterogeneous task interfaces rather than an additional variable controlled by our model: task-specific heads implement the required outputs, while the continual learner must preserve reusable representations across them.

In real applications, the two forms of heterogeneity may occur together. A system may first learn text-only sentiment classification, then adapt to named entity recognition, and finally incorporate paired images for multimodal aspect extraction. The task-interface transition requires the shared representation to serve different heads, whereas the modality transition introduces visual information that can overwrite text-only knowledge.

To address these challenges, we propose \textbf{\method{}} (\methodfull{}), built upon a mixture-of-experts architecture. \textbf{Task-Aware Mixture-of-Experts (TA-MoE)} maintains a fixed-capacity pool of LoRA experts~\cite{hu2022lora}. Task-aware Top-$K$ routing enables reuse, while freezing the most activated experts after each task protects established transformations. A gate is shared only between the text-only and multimodal variants of the same task type, allowing the later variant to reuse previously learned routing patterns. \textbf{Residual-Bridged Mixture-of-Experts (RB-MoE)} separately adapts fused image-text features and adds them to the text representation through a learned gate. This residual path provides every task head with a stable text-centered interface while permitting visual evidence to contribute when available.

Our contributions are summarized as follows:
\begin{itemize}
    \item We formulate and benchmark a practical setting where models sequentially learn tasks with heterogeneous input modalities and prediction interfaces. Two eight-task sequences from Twitter2015/2017~\cite{zhang2018adaptive,lu2018visual,yu2019adapting,ye2023twitter} cover sentence classification and structured extraction in text-only and multimodal forms.
    \item We propose \method{}, featuring TA-MoE with a fixed expert pool and Top-$K$ freezing for knowledge retention, and RB-MoE with adaptive residual gating for stable cross-modal transitions.
    \item Extensive experiments demonstrate substantial gains over competitive continual-learning baselines with minimal forgetting.
\end{itemize}

The source code and implementation details for \method{} are available at \url{https://github.com/GuardHairline/CHCL}.

\begin{table*}[t]
\centering
\small
\begin{tabular}{lll}
\toprule
\textbf{Task Pair} & \textbf{Prediction Interface} & \textbf{Target} \\
\midrule
ASC / MASC~\cite{dong2014adaptive,xu2019multimodal} & Sentence classification & Sentiment label \\
ATE / MATE~\cite{pontiki2014semeval,wu2020multimodal} & Sequence labeling & Aspect spans \\
NER / MNER~\cite{sang2003introduction,yu2020improving} & Sequence labeling & Typed entity spans \\
ABSA / MABSA~\cite{pontiki2014semeval,ju2021joint} & Sequence labeling & Aspect spans with sentiment \\
\bottomrule
\end{tabular}
\caption{Task interfaces. Each task has a text-only and a multimodal variant; the latter additionally receives an image.}
\label{tab:tasks}
\end{table*}

\section{Related Work}

\subsection{Continual Learning}

Continual learning aims to enable models to acquire new knowledge while retaining previously learned capabilities~\cite{de2021continual,wang2024comprehensive}. Existing methods address catastrophic forgetting through three paradigms. \textbf{Regularization-based} methods, including EWC~\cite{kirkpatrick2017overcoming}, SI~\cite{zenke2017continual}, and MAS~\cite{aljundi2018memory}, constrain updates to important parameters but struggle when tasks have conflicting optima. \textbf{Replay-based} methods~\cite{rolnick2019experience,lopez2017gradient} store old samples, incurring storage costs that are particularly relevant for multimodal data. \textbf{Architecture-based} methods~\cite{rusu2016progressive,mallya2018packnet} isolate task parameters, but often grow with the number of tasks. Recent vision-language work adapts pretrained models through prompts or lightweight modules~\cite{zheng2023preventing,yu2024boosting,chen2025clmoe}, while multimodal instruction-tuning studies sequential capabilities through a unified generation interface~\cite{zhang2025mergerealign,li2025mllmcl}. Our setting instead requires a shared representation to support multiple discriminative heads while the available modalities also change.

\subsection{Mixture-of-Experts for Continual Learning}

MoE architectures~\cite{shazeer2017outrageously,fedus2022switch} route inputs to specialized subnetworks, offering natural parameter isolation for continual learning~\cite{cai2025moesurvey}. For each new task, the MoE-Adapters framework~\cite{yu2024boosting} adds a task-specific router while keeping its pool of LoRA experts fixed. CL-MoE applies momentum expert consolidation to continual visual question answering~\cite{chen2025clmoe}. Task-aware experts have also been used for continual information extraction in MOLE-CIE~\cite{wang2025moleie} and for embodied continual learning~\cite{liu2025taskmoile}. Recent parameter-efficient methods sharpen the scalability question: DAC sparsely composes rank-1 experts~\cite{fa2026dac}, LiLoRA factorizes task-specific updates for continual visual instruction tuning~\cite{che2026lilora}, and MoBLoRA mixes shared orthogonal bases~\cite{chen2026moblora}. DeLo studies continual missing-modality learning with modality-specific factor pools and task-key routing~\cite{liu2026delo}. In contrast, \method{} keeps a fixed pool, protects experts according to observed activation, and introduces a dedicated residual MoE to bridge text-only and paired-image tasks with different discriminative heads.

\section{Methodology}

\subsection{Formulation}

Given a sequence of tasks $\mathcal{T} = [T_i]_{i=1}^{|\mathcal{T}|}$, our purpose is to learn each task $T_i$ sequentially without maintaining a replay buffer, while maintaining performance on all learned tasks. Following the Task-Incremental Learning (TIL) setting~\cite{vandeven2022three}, task identity is known during both training and inference. Each task $T_i = (m_i, h_i, \mathcal{D}_i)$ is defined by modality $m_i \in \{\text{text-only}, \text{multimodal}\}$, a task-specific prediction head $h_i \in \{\text{classification}, \text{structured prediction}\}$, and dataset $\mathcal{D}_i = \{(x_j, y_j)\}_{j=1}^{|\mathcal{D}_i|}$. For each sample, the input $x_j$ consists of a tokenized text sequence $\mathbf{t}_j = [t_1, t_2, \ldots, t_L]$. For multimodal tasks, $x_j$ additionally includes an RGB image $\mathbf{I}_j \in \mathbb{R}^{H \times W \times 3}$. For sentence classification (ASC, MASC), $y_j \in \{1, \ldots, C\}$ is a sentiment class; for structured-prediction tasks (ATE, NER, ABSA), $y_j = [y_1, \ldots, y_L]$ is a sequence of tags yielding the entity or aspect terms contained in the input sentence. Our benchmark comprises four task types, each with text-only and multimodal variants. Table~\ref{tab:tasks} summarizes the input/output specifications for the paired tasks on Twitter2015~\cite{yu2019adapting,ye2023twitter} dataset.

\subsection{Framework Overview}

\begin{figure*}[!t]
    \centering
    \includegraphics[width=\textwidth]{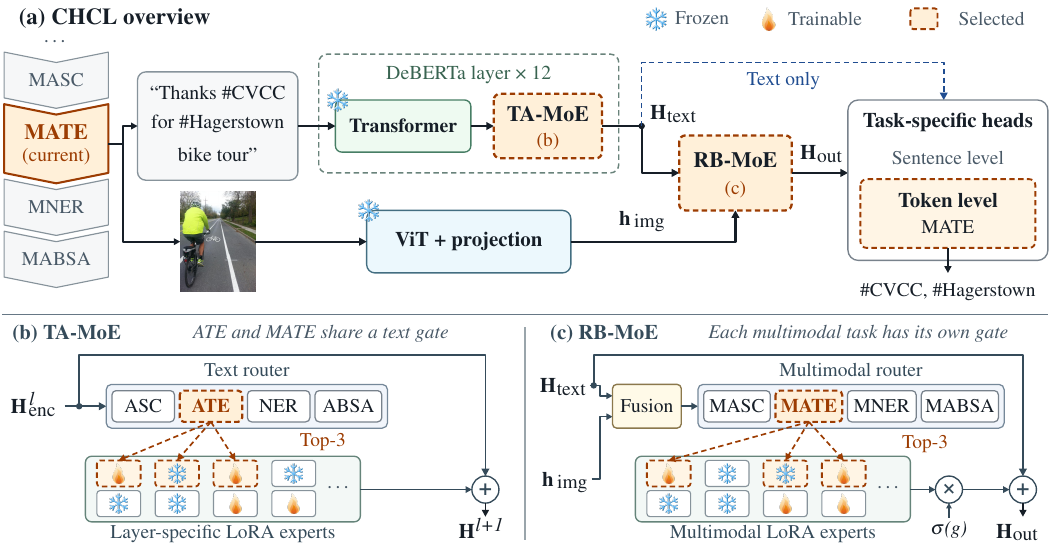}
    \caption{
    Overview of \method{} for MATE. (a) The text encoder maps $\mathbf{H}^{0}$ to $\mathbf{H}^{12}=\mathbf{H}_{\text{text}}$. Text-only tasks bypass RB-MoE. (b) After each frozen DeBERTa layer $l$, ATE and MATE share the gate $W_{g,l}^{(\text{ATE})}$ to select layer-specific experts $E_{l,i}$. (c) RB-MoE fuses image and text features, routes them with $W_m^{(\text{MATE})}$, and adds a gated update to $\mathbf{H}_{\text{text}}$. Each router uses one of four gates to select three experts per sequence. Expert positions and states are illustrative.}

    \label{fig:framework}
\end{figure*}

Figure~\ref{fig:framework} illustrates the \method{} architecture. Given an arriving task $T_i$, our dual-encoder framework supports both text-only and multimodal tasks. Specifically, the input text sequence $\mathbf{t}_j = [t_1, \ldots, t_L]$ is fed into the frozen DeBERTa-v3-base~\cite{he2021deberta}, which produces contextual representations. The encoders remain frozen to preserve pretrained knowledge, with adaptation through injected trainable modules. %
To enable task-specific adaptation without modifying the frozen encoders, we inject \emph{task-aware mixture-of-experts} (TA-MoE) modules into each transformer layer of the text encoder. Each TA-MoE contains a fixed pool of $N$ LoRA experts and a task-aware router that determines expert activation. Interleaving frozen Transformer layers with TA-MoE modules yields the text-adapted representation $\mathbf{H}_\mathrm{text}$.

For multi-modal tasks with image input $\mathbf{I}_j$, the frozen ViT encoder (i.e. ViT-B/16 pretrained on ImageNet-21k~\cite{dosovitskiy2020image}) produces image features $\mathbf{h}_\mathrm{img}$. To effectively fuse text features and image features for continual learning, we propose a \emph{residual-bridged mixture-of-experts} (RB-MoE) module. RB-MoE employs its own task-aware router and MoE mechanism to transform the fused cross-modal features, followed by a residual bridge with adaptive gate that controls the contribution of fused information. This module maintains consistent feature distributions for classifiers during multi-modal training, yielding the final representations $\mathbf{H}_\mathrm{out}$.

Finally, we adopt task-specific classifiers, with sequence-labeling loss for structured-prediction tasks and classification loss for sentence-level tasks. The corresponding head takes the final representations ($\mathbf{H}_{\text{out}}$ for multi-modal or $\mathbf{H}_{\text{text}}$ for text-only tasks) as input and produces predictions $\hat{y}_j$. Next we introduce the components in detail.

\subsection{Task-Aware Mixture-of-Experts}
\label{sec:moe}

A core challenge in our setting is enabling the model to adapt to diverse sequential tasks without suffering from catastrophic forgetting. To address this, we design a \emph{task-aware mixture-of-experts} (TA-MoE) module injected after each frozen transformer layer's output. Each layer selects $K=3$ of $N=24$ experts per sequence and applies them to all tokens.

\subsubsection{Text-Modal Router with Shared Gate}
Since tasks of the same type share similar semantic requirements despite differing modalities, the text-modal router employs a \textit{shared gate} mechanism to balance task specialization with knowledge transfer.

Starting from the embedding output $\mathbf{H}^0$, each transformer layer $l \in [0, L_\mathrm{max}-1]$ produces encoded hidden states $\mathbf{H}^l_{\text{enc}}\in\mathbb{R}^{L\times{d}}$. We extract the [CLS] representation $\mathbf{h}^l \in \mathbb{R}^{d}$ from $\mathbf{H}^l_{\text{enc}}$. Then $\mathbf{h}^l$ is used by the TA-MoE router to select the most relevant $K$ experts from the expert pool. We use a \textit{shared gate} mechanism: instead of maintaining separate gates for each of the 8 tasks, we maintain only 4 task-type-specific gate weight matrices per layer $W_{g,l}^{(\tau)} \in \mathbb{R}^{N \times d}$ corresponding to the 4 task types $\tau \in \{\text{ASC}, \text{ATE}, \text{NER}, \text{ABSA}\}$. Crucially, text-only and multi-modal versions of the same task type share the same gate. For example, ASC and MASC both use $W_{g,l}^{(\text{ASC})}$ within layer $l$. This design exploits the observation that these task pairs share underlying semantic requirements and differ primarily in input modality rather than prediction objectives.

Given the task's type $\tau$, the router computes routing logits $\mathbf{s} \in \mathbb{R}^{N}$ for all $N$ experts:
\begin{equation}
\mathbf{s} = W_{g,l}^{(\tau)} \mathbf{h}^l + \epsilon
\end{equation}
where $\epsilon \sim \mathcal{N}(0, \sigma_n^2)$ is Gaussian noise used during training only. The final routing weights $\mathbf{w} = [w_1, \ldots, w_N]$ are computed via Top-$K$ selection followed by softmax normalization:
\begin{equation}
\mathbf{w} = \text{Softmax}\left(\text{Top-}K\left(\mathbf{s}\right)\right)
\end{equation}
where the Top-$K$ function selects the $K$ experts with highest scores in $\mathbf{s}$, setting all other scores to $-\infty$ before softmax normalization. This produces a normalized weight vector $\mathbf{w} = [w_1, \ldots, w_N]$ where each element $w_i \in [0, 1]$ represents the activation weight for expert $i$, with $\sum_{i \in \text{Top-}K} w_i = 1$.

\subsubsection{Text-Modal Mixture-of-Experts}
At layer $l$, let $E_i$ denote the local LoRA~\cite{hu2022lora} expert $E_{l,i}$. For input $\mathbf{X}=\mathbf{H}^l_{\text{enc}}$, its output is
\begin{equation}
E_i(\mathbf{X}) = 2\,D(\mathbf{X}) \bigl(W_A^{(l,i)}\bigr)^{\!\top} \bigl(W_B^{(l,i)}\bigr)^{\!\top}
\label{eq:moe_expert}
\end{equation}
where $W_A^{(l,i)} \in \mathbb{R}^{r \times d}$ and $W_B^{(l,i)} \in \mathbb{R}^{d \times r}$. We use rank $r=8$ and scale $\alpha/r=16/8=2$. $D$ applies dropout with probability $0.1$ during training and is the identity at inference. We use Kaiming initialization~\cite{he2015delving} for $W_A$ and initialize $W_B$ to zero, so each expert initially contributes zero.

Given routing weights $w_i \in [0, 1]$ for each expert, the TA-MoE output for layer $l$ is:
\begin{equation}
\mathbf{H}^{l+1} = \mathbf{H}^l_{\text{enc}} + \sum_{i \in \text{Top-}K} w_i \cdot E_i(\mathbf{H}^l_{\text{enc}})
\end{equation}
where $w_i$ denotes the normalized activation weight for expert $i$.%

This output $\mathbf{H}^{l+1}$ then serves as the input to the next frozen transformer layer, which produces:
\begin{equation}
\mathbf{H}^{l+1}_{\text{enc}} = \text{Transformer}^{l+1}(\mathbf{H}^{l+1})
\end{equation}

The final output $\mathbf{H}_{\text{text}} = \mathbf{H}^{L_{\max}} \in \mathbb{R}^{L \times d}$ feeds into task-specific classifiers (for text-only tasks) or the RB-MoE module (for multi-modal tasks).

We sum selection counts for each expert index over training samples and all 12 encoder layers. After each stage we freeze the weights at the three most selected indices in every layer. This activate-and-freeze strategy~\cite{yu2024boosting} protects the indices used most often across the encoder while retaining distinct weights at each depth. Later tasks can route to a frozen expert without changing it. Experts outside the cumulative frozen set remain trainable.

\subsection{Residual-Bridged Mixture-of-Experts}
\label{sec:bridge}

A critical challenge in continual learning across mixed modalities is to facilitate the integration of new sensory information (e.g., vision) while preserving the stability of previously acquired representations. To achieve this controlled and stable cross-modal adaptation, we introduce the \emph{residual-bridged mixture-of-experts} (RB-MoE) module. Its core function is to dynamically fuse multi-modal features with the text features from TA-MoE, while an adaptive gated residual bridge regulates the influence of the cross-modal pathway. This design enables the model to incorporate new modal inputs without causing disruptive distribution shifts, thereby maintaining performance stability across the entire task sequence.

\subsubsection{Feature Fusion}
For multi-modal tasks, we first extract and fuse features from both modalities. Given text hidden states $\mathbf{H}_{\text{text}} \in \mathbb{R}^{L \times d}$ (output from the final TA-MoE layer) and image input $\mathbf{I}_j$, we extract image features using the frozen ViT encoder:
\begin{equation}
\mathbf{h}_{\text{img}} = \text{Proj}(\text{ViT}(\mathbf{I}_j)) %
\end{equation}
where $\text{Proj}: \mathbb{R}^{d_{ViT}} \rightarrow \mathbb{R}^{d}$ is a linear projection that maps ViT's CLS token to the text feature space. To align the image feature with each position in the text sequence, we broadcast $\mathbf{h}_{\text{img}}$ along the sequence dimension and fuse via concatenation followed by a linear projection:
\begin{equation}
\mathbf{H}_{\text{fusion}} = [\mathbf{H}_{\text{text}}; \text{broadcast}(\mathbf{h}_{\text{img}})] W_{\text{fuse}} + \mathbf{b}_{\text{fuse}}
\end{equation}
where $\text{broadcast}(\mathbf{h}_{\text{img}}) \in \mathbb{R}^{L \times d}$ replicates the image feature across all $L$ positions. $W_{\text{fuse}} \in \mathbb{R}^{2d \times d}$ projects the concatenated features back to dimension $d$, and $\mathbf{b}_{\text{fuse}} \in \mathbb{R}^{d}$ is the bias vector.

\subsubsection{Multi-Modal Router}
RB-MoE employs a separate router to select from $N'=15$ cross-modal experts. Unlike the text-modal router that uses shared gates across task pairs, the multi-modal router maintains independent task-specific gates $W_m^{(\tau)} \in \mathbb{R}^{N' \times d}$ for each multi-modal task $\tau \in \{\text{MASC}, \text{MATE}, \text{MNER}, \text{MABSA}\}$. Given the [CLS] representation $\mathbf{h}_{\text{fusion}} \in \mathbb{R}^{d}$ from $\mathbf{H}_{\text{fusion}}$, the routing logits are computed as:
\begin{equation}
\mathbf{s}' = W_m^{(\tau)} \mathbf{h}_{\text{fusion}} + \epsilon
\end{equation} 
\begin{equation}
\mathbf{w}' = \text{Softmax}\left(\text{Top-}K'\left(\mathbf{s}'\right)\right)
\end{equation}
where $K'=3$. As in the text router, noise is used only during training. These weights determine which cross-modal experts are activated to transform the fused features. 

\subsubsection{Multi-Modal Mixture-of-Experts}
Using the routing weights $\mathbf{w}'$ from the router, the Top-$K'$ selected experts transform the fused features into adapted features:
\begin{equation}
\mathbf{H}_{\text{adapted}} = \sum_{i \in \text{Top-}K'} w_i' \cdot E_i'(\mathbf{H}_{\text{fusion}})
\label{eq:residual}
\end{equation}
where $E_i'$ denotes RB-MoE experts. %
Each expert $E_i'$ applies a LoRA transformation to adapt the cross-modal features for task-specific requirements.

\subsubsection{Residual Bridge with Adaptive Gate}
To stabilize the integration of cross-modal adaptations and maintain consistent representations across tasks, we introduce a gated residual connection within the RB-MoE module. This design does not solely aim to preserve a static ``text-modal'' representation, but rather to establish a stable and adjustable pathway for incorporating task-specific multi-modal features. 
\begin{equation}
\mathbf{H}_{\text{out}} = \mathbf{H}_{\text{text}} + \sigma(g) \cdot \mathbf{H}_{\text{adapted}}
\end{equation}
Here $\sigma$ is the sigmoid and $g$ is one learned scalar shared by all multimodal tasks. We initialize $g=0$, so $\sigma(g)=0.5$. Zero initialization of the LoRA output matrices makes the initial correction zero.

\subsection{Task-Specific Classifier}

After obtaining the final representations, we denote them as $\mathbf{F} \in \mathbb{R}^{L \times d}$, where $\mathbf{F} = \mathbf{H}_{\text{text}}$ for text-only tasks and $\mathbf{F} = \mathbf{H}_{\text{out}}$ for multi-modal tasks. We then apply the corresponding task-specific classifier and objective.

\subsubsection{Sentence-Level.} For sentiment classification, we use a standard two-layer MLP classifier on the CLS token representation $\mathbf{f} = \mathbf{F}[0, :]$, trained with weighted cross-entropy with class weights $[5,1,2]$ in label order:
\begin{equation}
\mathcal{L}_{\text{sent}} = -w_{y_j}\log P(y_j | \mathbf{f})
\end{equation}
where $y_j \in \{1, \ldots, C\}$ is the ground-truth sentiment class.

\subsubsection{Token-Level.} For sequence labeling, we apply a linear classifier followed by a conditional random field (CRF)~\cite{lafferty2001crf} layer to model tag dependencies. The CRF computes the conditional probability of the entire tag sequence by considering transition scores between consecutive tags:
\begin{equation}
\mathcal{L}_{\text{token}} = -\log P(y_j | \mathbf{F}) = -\log \frac{\exp(\text{score}(y_j, \mathbf{F}))}{\sum_{y'} \exp(\text{score}(y', \mathbf{F}))}
\end{equation}
where $y_j = [y_1, \ldots, y_L]$ is the ground-truth BIO tag sequence, the summation over $y'$ enumerates all possible tag sequences, and $\text{score}(y, \mathbf{F})$ combines emission scores and learned transition scores over the sequence. During inference, we use the Viterbi algorithm~\cite{viterbi1967error} to efficiently decode the most probable tag sequence.

\begin{table*}[t]
\centering
\small
\setlength{\tabcolsep}{3pt}
\begin{tabular}{l|ccc|ccc|ccc|cc}
\toprule
& \multicolumn{3}{c|}{\textbf{Twitter2015}} & \multicolumn{3}{c|}{\textbf{Twitter2017}} & \multicolumn{3}{c|}{\textbf{TwitterMix}} & \multicolumn{2}{c}{\textbf{Average}} \\
\textbf{Method} & Last$\uparrow$ & FM$\downarrow$ & BWT$\uparrow$ & Last$\uparrow$ & FM$\downarrow$ & BWT$\uparrow$ & Last$\uparrow$ & FM$\downarrow$ & BWT$\uparrow$ & Last$\uparrow$ & FM$\downarrow$ \\
\midrule
\multicolumn{12}{c}{\textit{Seq-1: Text-Only $\rightarrow$ Multi-modal}} \\
\midrule
Finetune & 23.84 & 58.93 & -58.93 & 17.49 & 70.86 & -70.86 & 17.86 & 65.44 & -65.44 & 19.73 & 65.08 \\
Replay~\cite{rolnick2019experience} & 40.45 & 41.21 & -39.58 & 35.29 & 51.51 & -50.53 & 44.70 & 35.50 & -34.71 & 40.15 & 42.74 \\
EWC~\cite{kirkpatrick2017overcoming} & 12.18 & 72.36 & -72.36 & 18.44 & 70.08 & -70.08 & 18.95 & 64.46 & -64.46 & 16.52 & 68.97 \\
MAS~\cite{aljundi2018memory} & 19.43 & 63.83 & -63.83 & 25.78 & 61.38 & -61.38 & 19.68 & 63.65 & -63.65 & 21.63 & 62.95 \\
SI~\cite{zenke2017continual} & 25.40 & 56.55 & -56.55 & 18.56 & 69.46 & -69.46 & 22.20 & 61.04 & -61.04 & 22.05 & 62.35 \\
MoE-Adapters~\cite{yu2024boosting} & 25.10 & 43.76 & -43.73 & 17.47 & 63.55 & -63.55 & 16.06 & 63.11 & -63.11 & 19.54 & 56.80 \\
MOLE-CIE~\cite{wang2025moleie} & 54.98 & 26.57 & -25.79 & 49.51 & 37.07 & -36.40 & 44.55 & 37.25 & -36.70 & 49.68 & 33.63 \\
\midrule
\textbf{\method{} (Ours)} & \textbf{77.01} & \textbf{0.55} & \textbf{0.76} & \textbf{79.02} & \textbf{0.29} & \textbf{2.00} & \textbf{74.40} & \textbf{0.55} & \textbf{0.51} & \textbf{76.81} & \textbf{0.46} \\
\midrule
\multicolumn{12}{c}{\textit{Seq-2: Alternating Modality}} \\
\midrule
Finetune & 15.11 & 69.03 & -69.03 & 22.35 & 65.28 & -65.28 & 20.63 & 62.33 & -62.33 & 19.36 & 65.55 \\
Replay~\cite{rolnick2019experience} & 37.10 & 44.92 & -43.29 & 32.22 & 54.78 & -53.54 & 37.63 & 43.19 & -42.86 & 35.65 & 47.63 \\
EWC~\cite{kirkpatrick2017overcoming} & 20.27 & 62.56 & -62.56 & 21.65 & 66.35 & -66.35 & 26.16 & 56.12 & -56.12 & 22.69 & 61.68 \\
MAS~\cite{aljundi2018memory} & 20.06 & 62.65 & -62.65 & 20.34 & 68.09 & -68.09 & 16.94 & 66.57 & -66.57 & 19.11 & 65.77 \\
SI~\cite{zenke2017continual} & 22.82 & 60.07 & -60.07 & 18.80 & 69.32 & -69.32 & 18.50 & 64.79 & -64.79 & 20.04 & 64.73 \\
MoE-Adapters~\cite{yu2024boosting} & 20.86 & 54.11 & -53.66 & 15.11 & 67.48 & -67.48 & 13.94 & 62.53 & -61.53 & 16.64 & 61.37 \\
MOLE-CIE~\cite{wang2025moleie} & 32.95 & 52.20 & -50.33 & 57.38 & 27.28 & -26.14 & 44.76 & 36.88 & -36.10 & 45.03 & 38.79 \\
\midrule
\textbf{\method{} (Ours)} & \textbf{69.56} & \textbf{0.69} & \textbf{-0.66} & \textbf{76.72} & \textbf{1.51} & \textbf{-1.46} & \textbf{73.49} & \textbf{0.59} & \textbf{-0.08} & \textbf{73.26} & \textbf{0.93} \\
\bottomrule
\end{tabular}
\caption{Results across datasets and task sequences. Last: Final Average Micro-F1; FM: Forgetting Measure; BWT: Backward Transfer. Average Last and Average FM are computed over Twitter2015, Twitter2017, and TwitterMix within each sequence. Best results in \textbf{bold}.}
\label{tab:main}
\end{table*}

\section{Experiments and Analysis}

\subsection{Experimental Setup}

\paragraph{Datasets.}
We evaluate on three multi-modal datasets: Twitter2015, Twitter2017, and their combination TwitterMix. For aspect-level sentiment tasks (ASC, ATE, ABSA), we utilize the datasets originally constructed by Yu and Jiang~\cite{yu2019adapting} and refined by Ye et al.~\cite{ye2023twitter}. For NER tasks, we employ the Twitter2015 dataset from Zhang et al. \cite{zhang2018adaptive} and Twitter2017 from Lu et al. \cite{lu2018visual}.

\paragraph{Task Sequences.}
We evaluate on two task sequences to study different modality transition patterns:
\begin{itemize}
    \item \textbf{Seq-1} (Text-first): ASC $\rightarrow$ ATE $\rightarrow$ NER $\rightarrow$ ABSA $\rightarrow$ MASC $\rightarrow$ MATE $\rightarrow$ MNER $\rightarrow$ MABSA. This sequence first completes all text-only tasks before transitioning to multi-modal tasks, creating a single major distribution shift.
    \item \textbf{Seq-2} (Alternating): ASC $\rightarrow$ MASC $\rightarrow$ ATE $\rightarrow$ MATE $\rightarrow$ NER $\rightarrow$ MNER $\rightarrow$ ABSA $\rightarrow$ MABSA. This sequence alternates between text-only and multi-modal versions of the same task type, creating frequent modality switches that test cross-modal knowledge transfer.
\end{itemize}

\paragraph{Models.}
We use frozen DeBERTa-v3-base~\cite{he2021deberta} as the text encoder and frozen ViT-base-patch16-224-in21k~\cite{dosovitskiy2020image} as the image encoder. ASC and MASC use two-layer MLP classification heads, while ATE, NER, ABSA, MATE, MNER, and MABSA use linear--CRF sequence-labeling heads. \method{} inserts TA-MoE modules into the DeBERTa layers and activates RB-MoE only when paired images are available.

\paragraph{Baselines.}
We compare with: (1) \textbf{Finetune}: sequential fine-tuning without CL mechanisms; (2) \textbf{EWC}~\cite{kirkpatrick2017overcoming}: regularization-based method that constrains updates to important weights; (3) \textbf{MAS}~\cite{aljundi2018memory}: memory-aware synapses that estimate parameter importance; (4) \textbf{Replay}~\cite{rolnick2019experience}: experience replay with stored samples from previous tasks; (5) \textbf{MoE-Adapters}~\cite{yu2024boosting}: a fixed pool of LoRA experts with a new router for each task; (6) \textbf{SI}~\cite{zenke2017continual}: regularization based on parameter importance; and (7) \textbf{MOLE-CIE}~\cite{wang2025moleie}: mixture of LoRA experts with routing and gate reflection for continual information extraction. For fair comparison, all methods use the same backbone architectures (DeBERTa-v3-base + ViT-base) and task-specific head architecture.

\paragraph{Implementation and Repetition.}
Within each task pair, the two modalities share the text, labels, data splits and prediction head. For \method{}, both backbones are frozen. We set the Python, NumPy, and PyTorch (CPU and CUDA) random-number generators to seed 42. Table~\ref{tab:main} reports the mean of two runs for \method{} and one run per baseline configuration. Experiments are run on a single NVIDIA GeForce RTX 4090 GPU. Development scores selected epochs. The expert-count search used test Last to select $N$ and $K$. The reference run kept both the image and fusion projections frozen.

\paragraph{Evaluation Metrics.}
To match the prediction units, we use micro-F1 for classification and exact-span micro-F1 for sequence labeling. Last averages final task scores to measure overall performance. To quantify forgetting, FM averages the drop from each earlier task's best prior score to its final score. BWT measures backward transfer by comparing final scores with those immediately after each task was learned.

\subsection{Main Results}

As shown in Table~\ref{tab:main}, we present the results across three datasets and two task sequences. \method{} achieves 77.01\% on the Last metric of Twitter2015 Seq-1, substantially outperforming MOLE-CIE (54.98\%) by 22.03 points while maintaining near-zero forgetting (FM=0.55\% vs. 26.57\%). This gap widens on Twitter2017 (79.02\% vs. 49.51\%, +29.51 points) and Mix (74.40\% vs. 44.55\%, +29.85 points). Averaged equally over the three dataset settings, \method{} reaches an average Last score of 76.81\% and an average FM of 0.46\% on Seq-1, compared with MOLE-CIE's 49.68\% and 33.63\%, respectively.

On Seq-1, while MOLE-CIE suffers from negative backward transfer (BWT=-25.79\% to -36.70\%), \method{} achieves positive transfer (BWT=0.51\% to 2.00\%). The Seq-2 results further confirm robustness under alternating modalities: \method{} obtains an average Last score of 73.26\% and an average FM of 0.93\%, versus MOLE-CIE's 45.03\% and 38.79\%. Together, these comparisons support continual knowledge retention across heterogeneous task heads.

\begin{figure*}[t]
    \centering
    \includegraphics[width=\textwidth]{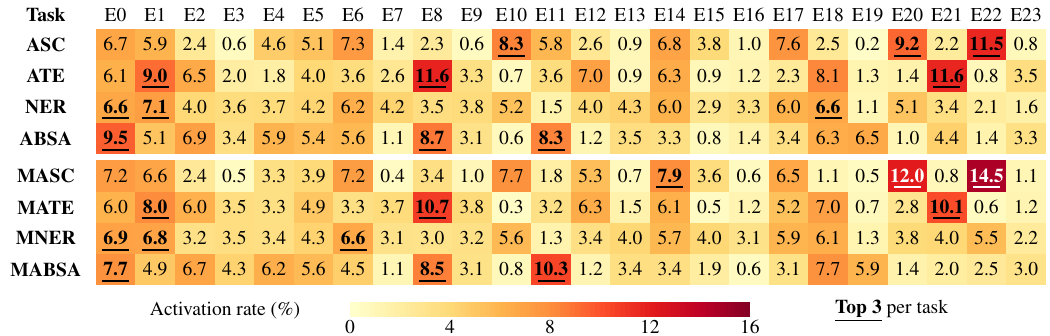}
    \caption{TA-MoE activation rates on Twitter2015 Seq-1. Counts are pooled over 12 layers and normalized by samples times layers times three selected experts. Bold underlined entries mark the three highest rates in each row before rounding. The gap separates text-only from multimodal stages.}
    \label{fig:expert_heatmap}
\end{figure*}

\subsection{Ablation Study}

We conduct an ablation study on Twitter2015 under Seq-1. Table~\ref{tab:component_ablation} reports the performance change relative to the full model in final average Micro-F1 (Last) and forgetting measure (FM). Each row reports one run. The full model uses separate routing gates for the four task types, sharing each text gate between the corresponding text-only and multimodal tasks. The shared-gate variants instead use a single gate across task types in the indicated module.

\begin{table}[t]
\centering
\small
\setlength{\tabcolsep}{3pt}
\begin{tabular}{lcccc}
\toprule
\textbf{Variant} & \textbf{Last}$\uparrow$ & \textbf{FM}$\downarrow$ & $\Delta$\textbf{Last} & $\Delta$\textbf{FM} \\
\midrule
Full \method{} & \textbf{77.01} & \textbf{0.55} & -- & -- \\
\midrule
\multicolumn{5}{l}{\textit{TA-MoE Components}} \\
\quad w/o Text-Modal MoE & 47.33 & 19.11 & -29.68 & +18.56 \\
\quad w/o Text-Modal MoE Freeze & 76.04 & 0.71 & -0.97 & +0.16 \\
\quad One shared text gate per layer & 74.34 & 4.09 & -2.67 & +3.54 \\
\midrule
\multicolumn{5}{l}{\textit{RB-MoE Components}} \\
\quad w/o Multi-Modal MoE & 69.23 & 2.92 & -7.78 & +2.37 \\
\quad w/o Multi-Modal MoE Freeze & 62.44 & 12.52 & -14.57 & +11.97 \\
\quad One shared bridge router gate & 75.83 & 0.41 & -1.18 & -0.14 \\
\quad w/o Residual Bridge & 29.70 & 46.48 & -47.31 & +45.93 \\
\quad Gate initialized at $g=10$ & 74.89 & -0.09 & -2.12 & -0.64 \\
\bottomrule
\end{tabular}
\caption{Ablation study (Twitter2015, Seq-1). $\Delta$ is computed from the displayed scores. The full model used 24 text experts per layer. Variants were configured with 15, so differences can also reflect changes in capacity.}
\label{tab:component_ablation}
\end{table}

\paragraph{Analysis of TA-MoE.}
Replacing TA-MoE with a single LoRA leads to a drop of 29.68 points in Last and large forgetting (FM=19.11\%). Disabling text expert freezing has a much smaller impact (Last=76.04\%, $\Delta$FM=+0.16). Sharing one routing gate across all task types within each layer yields Last=74.34\% and $\Delta$FM=+3.54.

\paragraph{Analysis of RB-MoE.}
Without the multimodal MoE layer, Last drops by 7.78 points. Disabling the freezing mechanism for multimodal experts leads to greater forgetting (FM=12.52\%, $\Delta$FM=+11.97) than disabling text expert freezing. Sharing one router gate across multimodal tasks gives Last=75.83\% and FM=0.41\%.

\paragraph{Analysis of the Residual Bridge.}
Removing the residual bridge produces the largest drop (Last=29.70\%, $\Delta$Last=$-47.31$) and severe forgetting (FM=46.48\%). This variant also removes the direct text path, so the drop cannot be attributed to the cross-modal experts alone. Initializing the gate at $g=10$ ($\sigma(g)\approx 1$) instead of $g=0$ yields a milder drop of 2.12 points in Last and a reduction of 0.64 points in FM.

\paragraph{Freezing across seeds.}
In a separate Twitter2015 Seq-1 experiment with matched expert counts and seeds 42, 43, and 44, freezing text experts reduced mean FM from $1.002\pm0.542$ to $0.572\pm0.295$. Last was $76.053\pm0.741$ without freezing and $75.762\pm0.244$ with freezing (mean $\pm$ sample standard deviation). Freezing thus reduced forgetting and the spread of final scores, with a small decrease in mean Last.

\paragraph{Paired routing.}
We also tested routing and task order in a separate set of single runs on Twitter2015 with seed 42 and development-set checkpoint selection. On Seq-1, using separate text routers for the two modalities of each task type added 884{,}736 parameters and lowered Last from 76.136 to 75.472. The experts, heads, and bridge were otherwise unchanged.

\paragraph{Task order.}
With paired routing, the text-first order yielded Last 76.136 and BWT $+0.628$. Reversing it gave 76.373 and $+0.982$. A prespecified shuffle (NER, MATE, ASC, MABSA, ABSA, MASC, MNER, ATE) gave 76.967 and $-0.382$. Last varied by less than one point across these orders, although the shuffle had negative BWT.

\subsection{Analysis of Parameter Efficiency}
Table~\ref{tab:param_analysis} separates parameter storage from the number of parameters assigned to the optimizer on Twitter2015 Seq-1. Both pretrained backbones remain frozen.

\begin{table}[t]
\centering
\small
\begin{tabular}{lr}
\toprule
Quantity & Parameters \\
\midrule
Text experts & 3{,}538{,}944 \\
Stored text router parameters & 1{,}105{,}920 \\
Task heads & 607{,}687 \\
Bridge alone & 241{,}921 \\
Frozen projection and fusion & 0.591M + 1.180M \\
Non-backbone storage incl. heads & 7.265M \\
In optimizer, by stage & 2.511M--4.782M \\
\bottomrule
\end{tabular}
\caption{Twitter2015 Seq-1 parameter counts. The storage total includes the bridge and both frozen projections.}
\label{tab:param_analysis}
\end{table}

The residual bridge accounts for 241{,}921 of the 7.265M parameters stored outside the backbones, including the prediction heads. The optimizer contains 2.511M to 4.782M parameters depending on the stage. These counts include parameters that may not be active for every input.

\subsection{Expert Activation Distribution}
Figure~\ref{fig:expert_heatmap} makes the routing evidence explicit. E0, E1, E6, and E17 are activated across most tasks, whereas E20/E22 favor sentiment tasks, E8/E21 favor extraction tasks, and E11 is prominent for joint aspect--sentiment prediction. ABSA reuses experts associated with both sentiment and extraction, indicating that routing follows functional task relationships rather than a binary distinction between sentence and sequence outputs. Meanwhile, E3, E9, E15, and E16 never rank among the three most frequently selected indices in any row. This supports expert reuse and remaining capacity for the evaluated stream, but not unbounded scalability; longer streams may require expert replenishment or merging.

\section{Conclusion}

We study continual learning over text-only and vision-language tasks with heterogeneous prediction interfaces. \method{} combines a fixed, sparsely routed TA-MoE with an RB-MoE residual path that incorporates visual features without destabilizing text representations. Across two eight-task orders, it improves final performance and forgetting over strong baselines. The current fixed pool is effective for the evaluated stream; testing capacity management on longer and broader-domain sequences remains future work.

\section*{Acknowledgments}
This work is supported by the National Natural Science Foundation of China (No.~62406151 and No.~62607054).

\clearpage
\raggedbottom
\par\medskip\noindent{\large\bfseries Appendix A. Experimental Setup\par}\smallskip\noindent\ignorespaces
\par\medskip\noindent\textbf{Paired benchmarks.}\quad\ignorespaces
Twitter2015 and Twitter2017 support four pairs of tasks. Each pair uses the same posts, labels, split boundaries and prediction head. A text-only task receives the post alone. Its multimodal counterpart additionally receives the original image. TwitterMix pools the corresponding splits from both years.

\par\medskip\noindent\begin{minipage}{\dimexpr\linewidth+0pt\relax}\centering\small\setlength{\tabcolsep}{1.8pt}\renewcommand{\arraystretch}{1.39}
\begin{tabular*}{\linewidth}{@{\extracolsep{\fill}}lrrr@{}}\toprule
Task pair & Train & Dev & Test \\\midrule
Twitter2015 &  &  &  \\
ASC / MASC & 3179 & 1122 & 1037 \\
ATE / MATE & 2101 & 727 & 674 \\
ABSA / MABSA & 2101 & 727 & 674 \\
NER / MNER & 3895 & 969 & 3168 \\
\midrule Twitter2017 &  &  &  \\
ASC / MASC & 3562 & 1176 & 1234 \\
ATE / MATE & 1745 & 577 & 587 \\
ABSA / MABSA & 1745 & 577 & 587 \\
NER / MNER & 2981 & 647 & 637 \\
\bottomrule\end{tabular*}
\captionof{table}{Examples per task in each paired benchmark.}\end{minipage}\par\smallskip
For aspect sentiment classification, each annotated aspect yields one example. We store the text with a target placeholder, the target string, its label and the image filename. For sequence labeling, we reconstruct the sentence and group annotations for the same sentence.

\par\medskip\noindent{\large\bfseries Baseline Hyperparameters\par}\smallskip\noindent\ignorespaces
The seven baselines in Table 2 use batches of 16 and at most 20 epochs per stage, with an early stopping patience of five epochs.

\par\medskip\noindent\textbf{Fine-tuning and regularization.}\quad\ignorespaces
Finetune, EWC, MAS, SI and Replay use a base learning rate of $10^{-5}$. EWC starts with $\lambda=0.01$ and MAS uses $\epsilon=0.001$. For SI, after $t$ previous tasks we set $\epsilon_t=0.1/(1+0.5t)$.

\par\medskip\noindent\textbf{Expert models.}\quad\ignorespaces
MoE-Adapters selects two of 22 experts and uses a load-balancing coefficient of 0.01. MOLE-CIE uses 13 experts, comprising eight shared experts, one per task type and one fixed expert. Both baselines use rank-8 LoRA.

\par\medskip\noindent\textbf{Replay baseline.}\quad\ignorespaces
CHCL uses no replay buffer. The Replay baseline randomly stores $\max(1,\lfloor0.05n_s\rfloor)$ indices for each prior task of size $n_s$. This gives 1,019 indices at T8 on Twitter2015 Seq-1. The replay ratio is 0.5 and the frequency is one step.

\newpage
\par\medskip\noindent{\large\bfseries Optimization and Evaluation\par}\smallskip\noindent\ignorespaces
\par\medskip\noindent\textbf{CHCL optimization.}\quad\ignorespaces
For the paired tasks we use AdamW with batches of 16 for up to 20 epochs per stage. We select checkpoints on development data. LoRA uses rank 8, scaling $16/8$ and dropout 0.1. We use Kaiming initialization for the input factor and initialize the output factor to zero.

\par\medskip\noindent\begin{minipage}{\dimexpr\linewidth+0pt\relax}\centering\small\setlength{\tabcolsep}{1.8pt}\renewcommand{\arraystretch}{1.42}
\begin{tabular*}{\linewidth}{@{\extracolsep{\fill}}lrr@{}}\toprule
Task pair & Adapter & Head \\\midrule
ASC / MASC & 0.0002 & 0.0001 \\
ATE / MATE & 0.0002 & 0.0010 \\
NER / MNER & 0.0005 & 0.0010 \\
ABSA / MABSA & 0.0005 & 0.0020 \\
\bottomrule\end{tabular*}
\captionof{table}{CHCL learning rates for each task pair.}\end{minipage}\par\smallskip
For each multimodal task we cross adapter rates $\{1,2,5,10\}\times 10^{-4}$ with head rates $\{1,5,10,20\}\times 10^{-4}$. The development score selects one of the 16 pairs. We reuse it for the corresponding text task. Classification uses weighted cross-entropy with weights $(5,1,2)$ in label order. CRF heads minimize sequence negative log-likelihood.

\par\medskip\noindent\textbf{Evaluation metrics.}\quad\ignorespaces
Let $a_{i,j}$ be the test score for task $j$ after stage $i$. We use example-level micro-F1 for classification and exact-span micro-F1 for tagging. For $T$ stages, let $p_j=\max_{j\le i<T}a_{i,j}$ be the best prior score for task $j$.

\begin{align*}
\mathrm{Last}&=\frac1T\sum_{j=1}^{T}a_{T,j},\\
\mathrm{FM}&=\frac1{T-1}\sum_{j=1}^{T-1}(p_j-a_{T,j}),\\
\mathrm{BWT}&=\frac1{T-1}\sum_{j=1}^{T-1}(a_{T,j}-a_{j,j}).
\end{align*}
Each task has equal weight. FM excludes the final checkpoint when finding the previous peak, so it can be negative. BWT measures change from the score immediately after learning each task.

\par\medskip\noindent\textbf{Reading the metrics.}\quad\ignorespaces
For ATE on Twitter2015 Seq-1 (Figure 4), the test score is 84.84 at T2, peaks at 89.43 at T7 and ends at 89.28. ATE therefore contributes a 0.15-point drop from its peak to FM and a 4.44-point gain over its initial score to BWT.

\par\medskip\noindent\textbf{Environment.}\quad\ignorespaces
The original runs used one RTX 4090. The training requirements specify PyTorch 2.3.1, Torchvision 0.18.1 and Transformers 4.30.2.

\newpage
\par\medskip\noindent{\large\bfseries B. Component Ablations\par}\smallskip\noindent\ignorespaces
Table 7 gives the absolute scores for selected ablations from Table 3 on Twitter2015 Seq-1.

\par\medskip\noindent\begin{minipage}{\dimexpr\linewidth+0pt\relax}\centering\small\setlength{\tabcolsep}{1.8pt}\renewcommand{\arraystretch}{1.39}
\begin{tabular*}{\linewidth}{@{\extracolsep{\fill}}llrrr@{}}\toprule
ID & Variant & Last & FM & BWT \\\midrule
A01$\star$ & CHCL & 77.01 & 0.55 & 0.76 \\
\midrule A02$\phantom{\star}$ & No text MoE & 47.33 & 19.11 & -16.99 \\
A03$\phantom{\star}$ & No text freezing & 76.04 & 0.71 & 0.88 \\
A04$\phantom{\star}$ & Shared text router & 74.34 & 4.09 & -2.21 \\
\midrule A05$\phantom{\star}$ & No multimodal MoE & 69.23 & 2.92 & -2.72 \\
A06$\phantom{\star}$ & No bridge freezing & 62.44 & 12.52 & -12.52 \\
A07$\phantom{\star}$ & Shared bridge router & 75.83 & 0.41 & 0.42 \\
A08$\phantom{\star}$ & No residual bridge & 29.70 & 46.48 & -46.48 \\
\bottomrule\end{tabular*}
\captionof{table}{Ablations, one run per row. The star marks full CHCL. The full model uses 24 text experts per layer and the variants use 15.}\end{minipage}\par\smallskip
\par\medskip\noindent\textbf{Text experts.}\quad\ignorespaces
The model with a single text LoRA (A02) trails CHCL by 29.68 Last points. Retaining the pool but sharing a router across task types (A04) narrows the gap to 2.67 points. The pool therefore retains much of its utility even with a shared router in this comparison.

\par\medskip\noindent\textbf{Router sharing.}\quad\ignorespaces
The text router operates at every stage, whereas the bridge router operates only on multimodal inputs. Sharing across task types therefore affects more updates in A04 than in A07. This difference in scope may help explain the higher FM for A04 (4.09 vs. 0.41).

\par\medskip\noindent\textbf{Freezing in the bridge.}\quad\ignorespaces
Without bridge freezing (A06), forgetting concentrates in one task pair. ASC and MASC fall 49.18 and 39.83 points from their previous peaks. They share a prediction head, so their declines reflect two evaluations of the same classification interface.

\par\medskip\noindent\textbf{Residual path.}\quad\ignorespaces
A08 removes the direct text path along with the bridge. Its 47.31-point loss in Last therefore measures a joint change in the representation and the routing mechanism.

\par\medskip\noindent\textbf{The first multimodal update.}\quad\ignorespaces
From T4 to T5, the mean on the first four text tasks rises from 73.89 to 74.71 for CHCL but falls from 71.69 to 16.92 for A08. In A08, ASC still scores 65.09 at T5, while ATE, NER and ABSA each score below 3. All three require token-level predictions. This pattern is consistent with a role for the text path in preserving sequence labeling across modalities.

\newpage
\par\medskip\noindent{\large\bfseries Residual Gating and Expert Reuse\par}\smallskip\noindent\ignorespaces
In RB-MoE the output combines the text representation with a correction computed from fused features. The learned scalar $\sigma(g)$ scales this correction while the direct text path has unit weight.

\[\mathbf H_{\mathrm{out}}=\mathbf H_{\mathrm{text}}+\sigma(g)\,\mathbf H_{\mathrm{adapted}}.\]
\par\smallskip\noindent\begin{minipage}{\linewidth}\centering
\includegraphics[width=\linewidth]{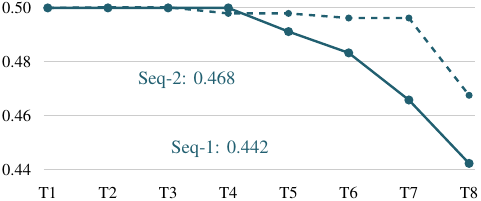}

\captionof{figure}{Residual weight on Twitter2015 after each stage. The solid line tracks Seq-1 and the dashed line tracks Seq-2.}\end{minipage}\par\smallskip
\par\medskip\noindent\textbf{Text-first sequence.}\quad\ignorespaces
The gate stays at its initial value through T4 because text-only tasks bypass the bridge. It decreases at each multimodal stage. The largest step comes at T8, when the output must encode both aspect spans and sentiment.

\par\medskip\noindent\textbf{Alternating sequence.}\quad\ignorespaces
The plateaus between multimodal updates in Seq-2 follow the same rule. Both runs end with a nonzero weight below its initial value. The weight scales the correction, but the size of that correction also depends on the expert outputs. The gate alone cannot quantify image use. The runs use 24 and 15 text experts, respectively, so they also differ in capacity.

\par\medskip\noindent\textbf{Routing after freezing.}\quad\ignorespaces
For each stage we sum the selection frequencies of expert indices frozen before that stage. In the Seq-1 run with 24 text experts, these indices still account for about half of all selections during multimodal learning.

After T8, the run in Figure 2 had frozen 11 of 24 text expert indices. The separate seed-42 routing control had frozen 12 of 24.

\par\medskip\noindent\begin{minipage}{\dimexpr\linewidth+0pt\relax}\centering\small\setlength{\tabcolsep}{1.8pt}\renewcommand{\arraystretch}{1.21}
\begin{tabular*}{\linewidth}{@{\extracolsep{\fill}}lrrrr@{}}\toprule
Stage & T5 & T6 & T7 & T8 \\\midrule
Frozen indices & 9 & 10 & 10 & 11 \\
Share (\%) & 55.1 & 54.7 & 48.8 & 53.7 \\
\bottomrule\end{tabular*}
\captionof{table}{Routing pooled across layers. Frozen experts remain available for inference.}\end{minipage}\par\smallskip
At T5, frozen indices occupy 37.5\% of the pool but receive 55.1\% of selections. This imbalance persists at T8 (41.7\% vs. 53.7\%). Freezing prevents weight updates while keeping these experts available to later tasks. The counts measure reuse frequency, independent of router weights.

\newpage
\par\medskip\noindent{\large\bfseries C. Text Expert Selection\par}\smallskip\noindent\ignorespaces
We vary pool size $N$ and the number of selected experts $K$ on Twitter2015 Seq-1. The two sweeps cover 32 configurations in 33 runs. A star marks the shared reference run.

\par\medskip\noindent\makebox[\linewidth][l]{\begin{minipage}{\dimexpr\linewidth+4pt\relax}\centering\fontsize{10}{11}\selectfont\setlength{\tabcolsep}{1.8pt}\renewcommand{\arraystretch}{1.55}
\begin{tabular*}{\linewidth}{@{\extracolsep{\fill}}lrrrrr@{}}\toprule
ID & $N$ & $K$ & Last & FM & BWT \\\midrule
T01$\phantom{\star}$ & 5 & 1 & 74.67 & 0.94 & -0.60 \\
T02$\phantom{\star}$ & 7 & 1 & 74.30 & 1.18 & -0.48 \\
T03$\phantom{\star}$ & 8 & 1 & 73.75 & 1.80 & -1.35 \\
T04$\phantom{\star}$ & 10 & 2 & 75.38 & 0.72 & -0.49 \\
T05$\phantom{\star}$ & 12 & 2 & 76.61 & 0.43 & 0.23 \\
T06$\phantom{\star}$ & 14 & 2 & 75.22 & 1.11 & -0.77 \\
T07$\phantom{\star}$ & 15 & 3 & 76.77 & 0.01 & 0.42 \\
T08$\phantom{\star}$ & 16 & 2 & 74.62 & 0.95 & -0.47 \\
T09$\phantom{\star}$ & 18 & 3 & 75.39 & 0.71 & -0.04 \\
T10$\phantom{\star}$ & 20 & 4 & 76.53 & 0.73 & 0.22 \\
T11$\phantom{\star}$ & 21 & 3 & 72.17 & 0.10 & 0.28 \\
T12$\star$ & 24 & 3 & \textbf{77.01} & \textbf{0.55} & \textbf{0.76} \\
T13$\phantom{\star}$ & 24 & 4 & 73.57 & 0.83 & -0.20 \\
T14$\phantom{\star}$ & 25 & 5 & 75.92 & 1.58 & -0.70 \\
T15$\phantom{\star}$ & 28 & 4 & 75.37 & 0.94 & -0.62 \\
T16$\phantom{\star}$ & 30 & 5 & 76.25 & 0.26 & 0.88 \\
T17$\phantom{\star}$ & 32 & 4 & 75.25 & 0.02 & 0.36 \\
T18$\phantom{\star}$ & 35 & 5 & 76.01 & 0.57 & -0.08 \\
\bottomrule\end{tabular*}
\captionof{table}{Text sweep with 15 bridge experts and three selected.}\end{minipage}}\par\smallskip
\par\medskip\noindent\textbf{Capacity and active experts.}\quad\ignorespaces
T07 and T12 select three experts per layer. The larger pool in T12 raises Last by 0.24 points but also raises FM by 0.54 points. These criteria favor different settings. Increasing capacity alone gives no consistent gain, as the intermediate pool sizes in T09 and T11 yield lower Last than T07.

\par\medskip\noindent\textbf{Routing at fixed capacity.}\quad\ignorespaces
T12 and T13 store the same 24 experts. Activating four instead of three lowers Last by 3.44 points and turns BWT negative. Under the same storage budget, using more experts per input did not improve retention in this comparison.

\par\medskip\noindent\textbf{Selection protocol.}\quad\ignorespaces
Development scores determine which checkpoint to keep for each stage. Test Last informed the choice of expert configuration. The tables describe sensitivity to expert settings on this stream.

\newpage
\par\medskip\noindent{\large\bfseries Bridge Expert Selection\par}\smallskip\noindent\ignorespaces
We next fix the text pool at $(24,3)$ and vary the bridge pool size $N^{\prime}$ and number of selections $K^{\prime}$. Both sweeps use Twitter2015 Seq-1. The star identifies the selected configuration.

\par\medskip\noindent\makebox[\linewidth][r]{\begin{minipage}{\dimexpr\linewidth+4pt\relax}\centering\fontsize{10}{11}\selectfont\setlength{\tabcolsep}{1.8pt}\renewcommand{\arraystretch}{1.45}
\begin{tabular*}{\linewidth}{@{\extracolsep{\fill}}lrrrrr@{}}\toprule
ID & $N'$ & $K'$ & Last & FM & BWT \\\midrule
B01$\phantom{\star}$ & 8 & 2 & 76.18 & 0.09 & 0.74 \\
B02$\phantom{\star}$ & 10 & 2 & 76.06 & 0.73 & -0.10 \\
B03$\phantom{\star}$ & 12 & 2 & 76.21 & 0.66 & 0.29 \\
B04$\phantom{\star}$ & 12 & 3 & 75.67 & 0.58 & -0.11 \\
B05$\phantom{\star}$ & 14 & 2 & 76.26 & 1.01 & -0.10 \\
B06$\star$ & 15 & 3 & \textbf{77.01} & \textbf{0.55} & \textbf{0.76} \\
B07$\phantom{\star}$ & 16 & 2 & 75.41 & 0.70 & -0.22 \\
B08$\phantom{\star}$ & 16 & 4 & 75.88 & 0.27 & 0.48 \\
B09$\phantom{\star}$ & 18 & 3 & 76.43 & 0.99 & 0.12 \\
B10$\phantom{\star}$ & 20 & 4 & 75.79 & 1.22 & -0.34 \\
B11$\phantom{\star}$ & 21 & 3 & 76.00 & 0.39 & 0.94 \\
B12$\phantom{\star}$ & 24 & 3 & 76.82 & -0.08 & 2.76 \\
B13$\phantom{\star}$ & 24 & 4 & 76.04 & 0.71 & 0.04 \\
B14$\phantom{\star}$ & 28 & 4 & 75.75 & 0.88 & -0.06 \\
B15$\phantom{\star}$ & 32 & 4 & 74.51 & 0.74 & -0.25 \\
\bottomrule\end{tabular*}
\captionof{table}{Bridge sweep with 24 text experts and three selected per layer.}\end{minipage}}\par\smallskip
\par\medskip\noindent\textbf{Shared reference.}\quad\ignorespaces
T12 and B06 report the same reference run with text $(24,3)$ and bridge $(15,3)$. A separate run of this configuration in the bridge sweep gave Last 75.57, FM 0.32 and BWT 0.26. Among the bridge sweep's own runs, $(24,3)$ had the highest Last (76.82).

\par\medskip\noindent\textbf{Bridge routing.}\quad\ignorespaces
Selecting four experts improves Last over two at a pool size of 16 (B07--B08), but trails three at a pool size of 24 (B12--B13). Since the alternatives differ, these pairs support tuning the active count for each pool size without establishing a universal optimum.

\par\medskip\noindent\textbf{Storage and optimization.}\quad\ignorespaces
The reference model stores 7.265M parameters outside the two backbones. As expert indices freeze and the active head changes, optimizer groups cover different subsets of these parameters.

\par\medskip\noindent\begin{minipage}{\dimexpr\linewidth+0pt\relax}\centering\small\setlength{\tabcolsep}{1.8pt}\renewcommand{\arraystretch}{1.21}
\begin{tabular*}{\linewidth}{@{\extracolsep{\fill}}lrrrr@{}}\toprule
Stage & 1 & 2 & 3 & 4 \\\midrule
Params (M) & 4.782 & 3.749 & 3.311 & 2.867 \\
\midrule Stage & 5 & 6 & 7 & 8 \\
Params (M) & 3.749 & 2.827 & 2.672 & 2.511 \\
\bottomrule\end{tabular*}
\captionof{table}{Parameters in optimizer groups, including those unused by some inputs.}\end{minipage}\par\smallskip
\newpage
\par\medskip\noindent{\large\bfseries D. Eight-Task Trajectories\par}\smallskip\noindent\ignorespaces
Each row represents a completed stage and each column a task. The boxed diagonal shows the current task. Full colors below it show earlier tasks. Both report test scores. Pale cells above it show development scores on future tasks. Only test scores enter Last, FM and BWT.

\par\smallskip\noindent\begin{minipage}{\linewidth}\centering
\includegraphics[width=\linewidth]{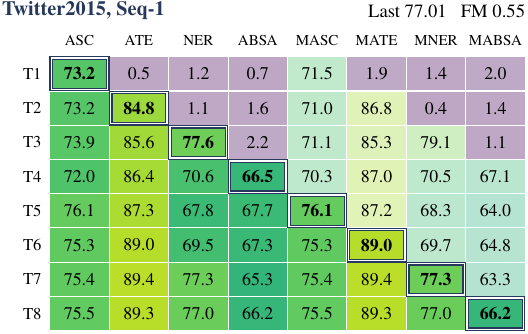}\par\smallskip
\includegraphics[width=\linewidth]{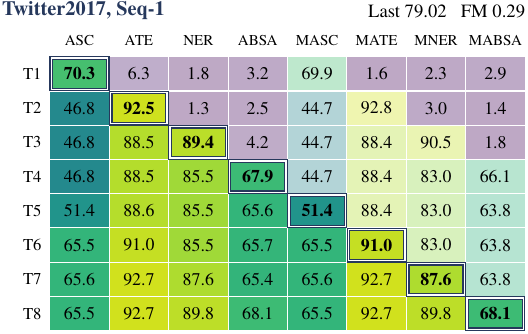}\par\smallskip
\includegraphics[width=\linewidth]{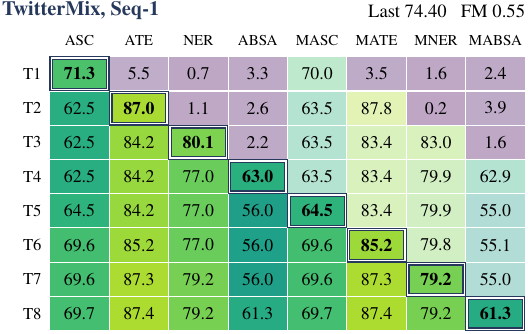}
\par\includegraphics[width=\linewidth]{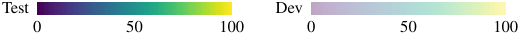}
\captionof{figure}{Text-first trajectories. On Twitter2015, NER drops to 67.8 at T5 and recovers to 77.3 after MNER at T7. The final 77.0 hides this temporary loss.}\end{minipage}\par\smallskip
\newpage
\par\medskip\noindent{\large\bfseries Alternating Modalities\par}\smallskip\noindent\ignorespaces
These are individual runs. Twitter2015 Seq-1 uses 24 text experts per layer and the other five use 15. In Seq-2 each text task immediately precedes its multimodal counterpart. All panels use the same 0--100 scale.

\par\smallskip\noindent\begin{minipage}{\linewidth}\centering
\includegraphics[width=\linewidth]{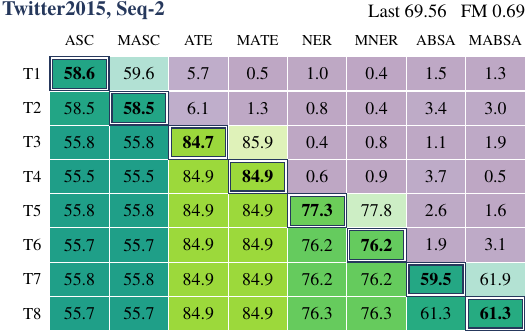}\par\smallskip
\includegraphics[width=\linewidth]{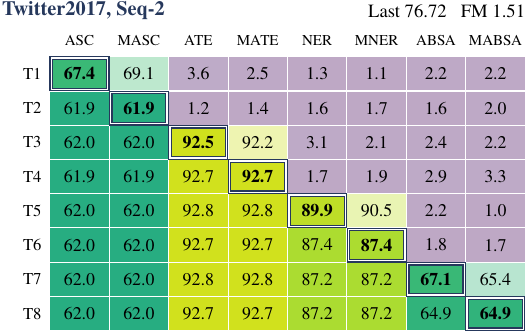}\par\smallskip
\includegraphics[width=\linewidth]{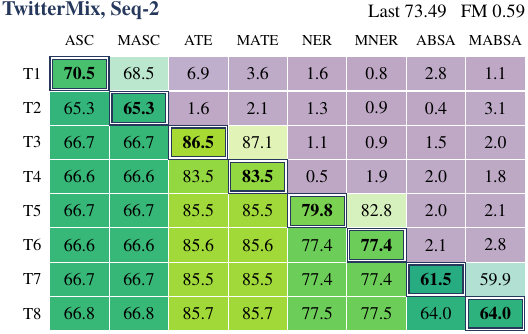}
\par\includegraphics[width=\linewidth]{Figures/legend.pdf}
\captionof{figure}{Alternating trajectories. Across all three streams, ATE ends within one point of its initial test score, while ASC declines in every stream. The aggregate mean masks this difference in retention.}\end{minipage}\par\smallskip
\newpage
\par\medskip\noindent{\large\bfseries E. Cross-Domain Evaluation\par}\smallskip\noindent\ignorespaces
The stream starts with Twitter2015 MABSA, followed by CoNLL-2003 NER (ACL W03-0419), Yelp review sentiment and Hateful Memes detection (Kiela et al., 2020, arXiv:2005.04790). Each task has separate training, development and test splits.

\par\medskip\noindent\textbf{Yelp subset.}\quad\ignorespaces
To limit training cost, we sample about 20,000 reviews from the Yelp Open Dataset, shuffle them with seed 42 and split them 80/10/10 for training, development and testing. Ratings of 1--2, 3 and 4--5 stars map to negative, neutral and positive labels. When available, we pair a review with a photo of the same business.

\par\medskip\noindent\begin{minipage}{\dimexpr\linewidth+0pt\relax}\centering\small\setlength{\tabcolsep}{1.8pt}\renewcommand{\arraystretch}{1.21}
\begin{tabular*}{\linewidth}{@{\extracolsep{\fill}}llrr@{}}\toprule
Stream & Model & Last & FM \\\midrule
Four domains & CHCL & 74.49 & 1.75 \\
 & MOLE-CIE & 55.64 & 26.07 \\
\midrule Text only & CHCL & 73.89 & 2.69 \\
 & MOLE-CIE (shared) & 68.09 & 12.51 \\
 & MOLE-CIE (native) & 56.18 & 7.97 \\
\bottomrule\end{tabular*}
\captionof{table}{Four-stage results. On the cross-domain stream, CHCL gains 18.85 Last points and reduces FM by 24.32 points relative to MOLE-CIE.}\end{minipage}\par\smallskip
\par\medskip\noindent\textbf{Text-only comparison.}\quad\ignorespaces
Matching the backbone reduces the Last gap from 17.71 to 5.80 points. The remaining gap on text tasks shows that the difference extends to a setting without image inputs.

\par\medskip\noindent{\large\bfseries Generative Model Comparison\par}\smallskip\noindent\ignorespaces
On Twitter2015 Seq-1, CHCL uses task-specific heads. LLaVA-1.5-7B (Liu et al., 2023, arXiv:2310.03744) uses LoRA and task prompts to generate text for the same eight tasks.

\par\medskip\noindent\begin{minipage}{\dimexpr\linewidth+0pt\relax}\centering\small\setlength{\tabcolsep}{1.8pt}\renewcommand{\arraystretch}{1.21}
\begin{tabular*}{\linewidth}{@{\extracolsep{\fill}}lrrr@{}}\toprule
Model & Last & FM & BWT \\\midrule
CHCL & 77.01 & 0.55 & 0.76 \\
LLaVA-1.5-7B & 62.87 & 0.94 & 0.43 \\
\bottomrule\end{tabular*}
\captionof{table}{Eight-stage comparison on Twitter2015 Seq-1.}\end{minipage}\par\smallskip
\par\medskip\noindent\begin{minipage}{\dimexpr\linewidth+0pt\relax}\centering\small\setlength{\tabcolsep}{1.8pt}\renewcommand{\arraystretch}{1.21}
\begin{tabular*}{\linewidth}{@{\extracolsep{\fill}}lrrr@{}}\toprule
Task pair & CHCL & LLaVA & $\Delta$ \\\midrule
ASC / MASC & 75.51 & 77.39 & -1.88 \\
ATE / MATE & 89.28 & 84.15 & +5.13 \\
NER / MNER & 77.04 & 48.01 & +29.03 \\
ABSA / MABSA & 66.23 & 41.93 & +24.30 \\
\bottomrule\end{tabular*}
\captionof{table}{Final micro-F1 averaged over each task pair. Differences use unrounded scores.}\end{minipage}\par\smallskip
The Last advantage comes from the three span prediction pairs, especially those requiring both boundaries and labels. LLaVA leads on sentiment classification. Different backbones prevent isolating the effect of the output format.

\newpage
\par\medskip\noindent{\large\bfseries Disjoint Cross-Year Streams\par}\smallskip\noindent\ignorespaces
T15/M17 uses Twitter2015 for text tasks and Twitter2017 posts with their own images and labels for multimodal tasks. T17/M15 reverses the assignments. Records linked by normalized text or image ID stay in one year and split. 

\par\smallskip\noindent\begin{minipage}{\linewidth}\centering
\includegraphics[width=\linewidth]{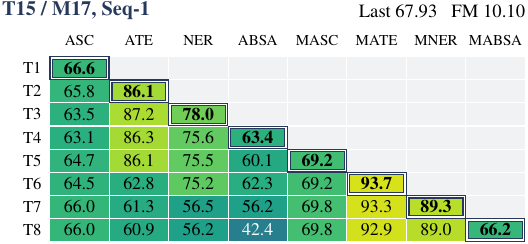}\par\smallskip
\includegraphics[width=\linewidth]{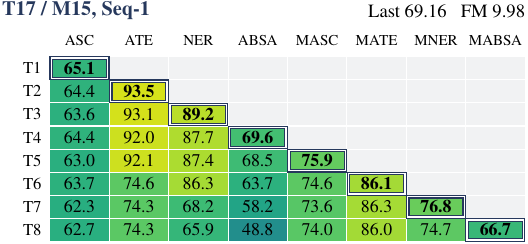}\par\smallskip
\includegraphics[width=\linewidth]{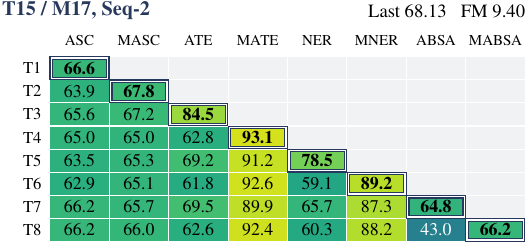}\par\smallskip
\includegraphics[width=\linewidth]{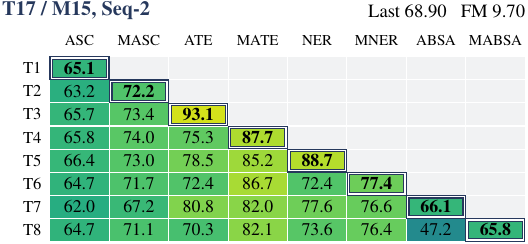}
\par\includegraphics[width=\linewidth]{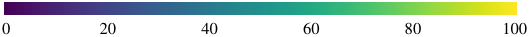}
\captionof{figure}{Disjoint streams, seed 42. Each row shows test scores on tasks learned so far.}\end{minipage}\par\smallskip
\par\medskip\noindent\textbf{Retention on new posts.}\quad\ignorespaces
Switching order changes Last by at most 0.26 points within each year assignment. Yet across all four streams, text ASC loses at most 2.39 points from first evaluation to the end, while the three text tagging tasks lose 15.06--25.22 points. Similar averages across orders coexist with uneven retention across tasks.

\newpage
\par\medskip\noindent{\large\bfseries F. Image-Only Adaptation\par}\smallskip\noindent\ignorespaces
We evaluate the same eight Twitter2015 tasks before and after adding image-only sentiment classification. In Seq-1, CHCL retains 75.94 points on these tasks, a drop of 0.01. MOLE-CIE loses 33.19 points.

\par\medskip\noindent\begin{minipage}{\dimexpr\linewidth+0pt\relax}\centering\small\setlength{\tabcolsep}{1.8pt}\renewcommand{\arraystretch}{1.21}
\begin{tabular*}{\linewidth}{@{\extracolsep{\fill}}lrr@{}}\toprule
Measure & CHCL & MOLE-CIE \\\midrule
Before (8) & 75.95 & 49.37 \\
After (8) & 75.94 & 16.19 \\
Change & -0.01 & -33.19 \\
\midrule Image only & 51.74 & 49.81 \\
Last (9) & 73.25 & 19.92 \\
FM (9) & 0.35 & 61.84 \\
\bottomrule\end{tabular*}
\captionof{table}{Seq-1. Changes use unrounded scores.}\end{minipage}\par\smallskip
\par\smallskip\noindent\begin{minipage}{\linewidth}\centering
\includegraphics[width=\linewidth]{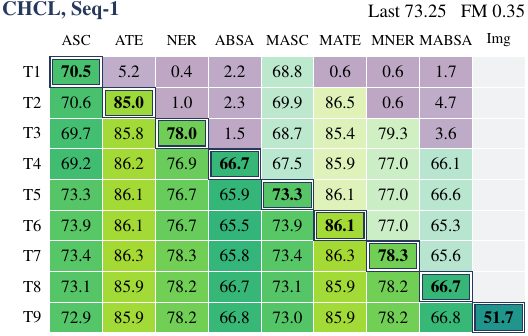}\par\smallskip
\includegraphics[width=\linewidth]{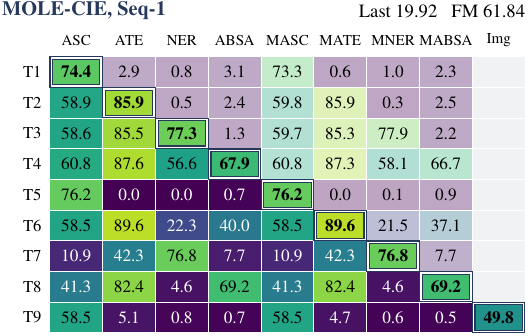}
\par\includegraphics[width=\linewidth]{Figures/legend.pdf}
\captionof{figure}{Seq-1. Img denotes the ninth task. Blank cells indicate missing evaluations. Test and development cells follow the convention in Section D.}\end{minipage}\par\smallskip
\par\medskip\noindent\textbf{Image-only data.}\quad\ignorespaces
We use aspect sentiment as a proxy label for the first 794 training, 280 development and 259 test annotations. The test set spans 165 images.

\newpage
\par\medskip\noindent{\large\bfseries Retention Across Task Orders\par}\smallskip\noindent\ignorespaces
In Seq-2, MOLE-CIE leads on the new task, yet CHCL leads on Last. Eight of the nine terms in Last measure old tasks. Retaining those scores can therefore outweigh a lower score on the incoming task.

\par\medskip\noindent\begin{minipage}{\dimexpr\linewidth+0pt\relax}\centering\small\setlength{\tabcolsep}{1.8pt}\renewcommand{\arraystretch}{1.21}
\begin{tabular*}{\linewidth}{@{\extracolsep{\fill}}lrr@{}}\toprule
Measure & CHCL & MOLE-CIE \\\midrule
Before (8) & 73.05 & 48.17 \\
After (8) & 72.97 & 16.45 \\
Change & -0.07 & -31.72 \\
\midrule Image only & 49.03 & 57.53 \\
Last (9) & 70.31 & 21.01 \\
FM (9) & 2.99 & 62.41 \\
\bottomrule\end{tabular*}
\captionof{table}{Seq-2. Changes use unrounded scores.}\end{minipage}\par\smallskip
\par\smallskip\noindent\begin{minipage}{\linewidth}\centering
\includegraphics[width=\linewidth]{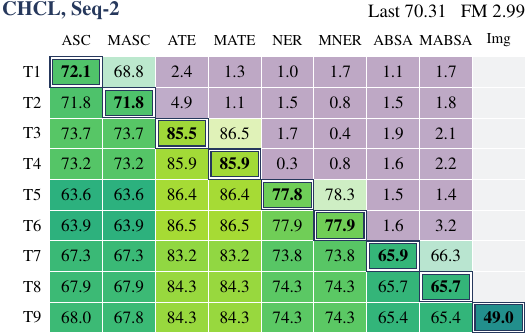}\par\smallskip
\includegraphics[width=\linewidth]{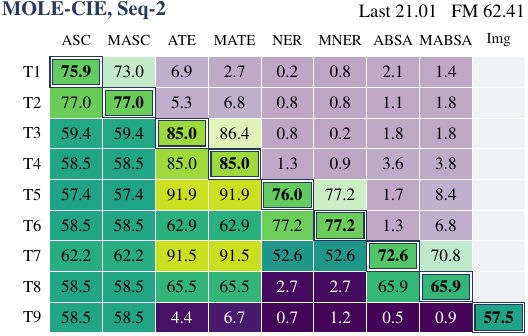}
\par\includegraphics[width=\linewidth]{Figures/legend.pdf}
\captionof{figure}{Seq-2. The last row measures all nine tasks. Last averages all nine scores. FM compares each earlier task with its best prior checkpoint.}\end{minipage}\par\smallskip
\par\medskip\noindent\textbf{Training protocol.}\quad\ignorespaces
Fusion uses the projected image twice without text. CHCL uses 15 experts in each pool. We select the best development checkpoint with patience five and a 20-epoch limit.

\end{document}